%% file: main.tex
\documentclass{article}
\PassOptionsToPackage{numbers,square,sort&compress}{natbib}

\usepackage[final]{neurips_2026}
\makeatletter
\renewcommand{\@noticestring}{RoboSynChallenge 2026}
\makeatother
\usepackage[T1]{fontenc}
\usepackage{booktabs}
\usepackage{array}
\usepackage{graphicx}
\usepackage{tabularx}
\usepackage{placeins}
\newcommand{\tableformat}{%
  \small
  \setlength{\tabcolsep}{4pt}%
  \renewcommand{\arraystretch}{1.08}%
}
\usepackage[pagebackref,hidelinks]{hyperref}
\AtBeginDocument{%
  \renewcommand*{\backref}[1]{}%
  \renewcommand*{\backrefalt}[4]{%
    \ifcase #1\relax
    \or \space Cited on page~#2.%
    \else \space Cited on pages~#2.%
    \fi
  }%
}

\title{Data Curation and Stage-wise Policies\\for RoboSynChallenge 2026}
\author{
  Jiong Liu\textsuperscript{2}\thanks{Jiong Liu, Kaifeng Pei, and Xiuwei Zhang contributed equally.}
  \quad Kaifeng Pei\textsuperscript{1}\footnotemark[1]
  \quad Xiuwei Zhang\textsuperscript{1}\footnotemark[1] \\
  Xiaoyu Zhang\textsuperscript{1}
  \quad Jiawei Jin\textsuperscript{2}
  \quad Shihua Li\textsuperscript{1}
  \quad Hu Cao\textsuperscript{1} \\[0.5em]
  {\normalfont \textsuperscript{1}Southeast University} \\
  {\normalfont \textsuperscript{2}Technical University of Munich} \\[0.5em]
  {\normalfont\small
    \href{mailto:jiong.liu@tum.de}{\texttt{jiong.liu@tum.de}}\quad
    \href{mailto:kaifeng.pei@seu.edu.cn}{\texttt{kaifeng.pei@seu.edu.cn}}\quad
    \href{mailto:xiuwei.zhang@seu.edu.cn}{\texttt{xiuwei.zhang@seu.edu.cn}}} \\
  {\normalfont\small
    \href{mailto:xiaoyu.zhang@seu.edu.cn}{\texttt{xiaoyu.zhang@seu.edu.cn}}\quad
    \href{mailto:jiawei.jin@tum.de}{\texttt{jiawei.jin@tum.de}}\quad
    \href{mailto:lsh@seu.edu.cn}{\texttt{lsh@seu.edu.cn}}\quad
    \href{mailto:hu.cao@seu.edu.cn}{\texttt{hu.cao@seu.edu.cn}}}
}

\begin{document}
\maketitle

\begin{abstract}
Team Hajimi uses $\pi_{0.5}$ (PI05) and SLA policies for the ten bimanual
tasks in RoboSynChallenge 2026. The base training pool contains 29,002
trajectories from official simulation, self-collected simulation, and
official real demonstrations. After filtering and conversion to a shared
joint-space format, we perform multi-task pretraining and adapt checkpoints
to individual tasks and pipette stages. Public-simulation evaluations of
100 trials per task achieve 91\% success on bell ringing, 87\% on mixer
operation, and 75\% on pipette manipulation. A separate study tests 25
execution-window settings with a fixed pipette checkpoint. Partial or
ineffective pressing dominates failures. Longer windows more often
recover partial presses than failures with no effective press, but do not
yield a consistent overall gain.
\end{abstract}

\section{Introduction}
RoboSynChallenge 2026 studies manipulation skills learned from synthesized
experience and limited real demonstrations~\citep{robosynchallenge}. Its
ten bimanual tasks combine grasping and transport with precise contact
operations. Learning across these tasks requires consistent observation
and action representations, while reliable execution requires effective
contact after the robot reaches the target region. Our pipette experiments
examine this final requirement through observed pressing outcomes.

We train PI05 and SLA~\citep{pi05,sla} on a pool of 29,002 trajectories
from official and self-collected demonstrations. Randomized simulation
collection expands scene coverage, while filtering removes failed and
invalid trajectories. A shared state and action format lets both policies
use the mixed data. We then adapt checkpoints to the data available for
each task and, for pipette manipulation, to individual stages.

This report gives the data recipes and training settings, followed by
public-simulation evaluations and the organizer's preliminary results.
A separate pipette study varies execution windows under a fixed checkpoint
and tracks button motion and matched scene outcomes.

\clearpage
\section{Training Data and Policy}
\subsection{Data and Training Configurations}
\paragraph{Data sources and filtering.}
The official simulation and real demonstrations differ for
\texttt{items\_handover} and \texttt{sample\_loading}. We therefore exclude
the official simulation demonstrations for these two tasks and collect
simulation demonstrations to combine with the official real data. For
\texttt{drawer\_open\_place}, we remove two official simulation trajectories
with joint-limit violations, retaining 998 trajectories.
Table~\ref{tab:data} lists the trajectory counts for all tasks.

Self-collected simulation demonstrations are generated by scripted
experts in the official RoboSynChallenge environment, using the official
task assets and success criteria. Randomization covers object layouts,
geometry and physical properties, camera calibration, lighting,
materials, image effects, and robot initialization. We retain successful
trajectories without numerical anomalies or joint-limit violations.

The collected data span several batches. Later batches use our local
\texttt{sim2real\_v3} pipeline, with nominal, full-range, and difficult
scenes assigned successful-trajectory quotas of 17\%, 50\%, and 33\%.
Camera calibration perturbations are sampled once per trajectory.
These batches are stored in LeRobot v3.0 at 25\,Hz with three
$640\times480$ RGB views and resampled to 10\,Hz for training.
The official pre-collected simulation data use LeRobot v2.1 at 25\,Hz.

\begin{table}[htbp]
  \centering
  \caption{Official simulation, collected simulation, and official real
  demonstration counts by task.}
  \label{tab:data}
  \tableformat
  \begin{tabular*}{\linewidth}{@{\extracolsep{\fill}}lrrrr@{}}
    \toprule
    \textbf{Task} & \textbf{Official sim} & \textbf{Collected sim} & \textbf{Official real} & \textbf{Total} \\
    \midrule
    Click bell & 1,000 & 2,213 & 60 & 3,273 \\
    Drawer open place & 998 & 3,720 & 60 & 4,778 \\
    Handle basket & 1,000 & 698 & 60 & 1,758 \\
    Item assembly & 1,000 & 1,073 & 60 & 2,133 \\
    Items handover & 0 & 964 & 60 & 1,024 \\
    Manipulate pipette & 1,000 & 1,539 & 60 & 2,599 \\
    Mixer operating & 1,000 & 4,423 & 60 & 5,483 \\
    Sample loading & 0 & 1,439 & 60 & 1,499 \\
    Table rearrangement & 1,000 & 3,610 & 60 & 4,670 \\
    Water pouring & 1,000 & 725 & 60 & 1,785 \\
    \midrule
    \textbf{Total} & \textbf{7,998} & \textbf{20,404} & \textbf{600} & \textbf{29,002} \\
    \bottomrule
  \end{tabular*}
\end{table}

\paragraph{Mixed pretraining.}
We initialize PI05 and SLA from their released base weights and train
on ten tasks using the mixture in Table~\ref{tab:pretraining}.
Intermediate checkpoints are saved for task-specific post-training.

\begin{table}[htbp]
  \centering
  \caption{Multi-task mixed pretraining configurations. Sampling
  percentages are ordered as official simulation, collected simulation,
  and official real demonstrations.}
  \label{tab:pretraining}
  \tableformat
  \begin{tabular*}{\linewidth}{@{\extracolsep{\fill}}llrrl@{}}
    \toprule
    \textbf{Method} & \textbf{Initialization} & \textbf{Tasks} & \textbf{Updates} & \textbf{Sampling (\%)} \\
    \midrule
    SLA & Official SLA base & 10 & 80,000 & 25/62.5/12.5 \\
    PI05 & Official PI05 base & 10 & 80,000 & 25/62.5/12.5 \\
    \bottomrule
  \end{tabular*}
\end{table}

SLA 28k, 30k, and 40k denote checkpoints saved after 28,000, 30,000,
and 40,000 mixed-pretraining updates, respectively.

\paragraph{Task-specific post-training.}
Table~\ref{tab:posttraining} lists the task-specific initialization,
data versions, sampling probabilities, and update counts. Clear400
replaces New500 in the corresponding handover run.

\begin{table}[htbp]
  \centering
  \caption{Task-specific post-training configurations. Counts are
  simulation/official real trajectories; updates are additional to
  the listed initialization.}
  \label{tab:posttraining}
  \tableformat
  \begin{tabularx}{\linewidth}{@{}ll
    >{\raggedright\arraybackslash}X
    >{\raggedright\arraybackslash}X
    >{\raggedright\arraybackslash}Xr@{}}
    \toprule
    \textbf{Task} & \textbf{Method} & \textbf{Initialization} & \textbf{\shortstack[l]{Data version\\(sim/real)}} & \textbf{\shortstack[l]{Sampling\\(\%)}} & \textbf{Updates} \\
    \midrule
    Items handover & SLA & SLA 28k
      & New500\newline(1,464/60)
      & O/N/R\newline36/58/6 & 14,772 \\
    Items handover & SLA & Official SLA base
      & New500\newline(1,464/60)
      & O/N/R\newline36/58/6 & 15,000 \\
    Items handover & SLA & SLA 28k $\to$ handover +10k
      & Clear400\newline(1,364/60)
      & O/N/R\newline30/60/10 & 5,000 \\
    Sample loading & SLA & Single-task PI05 22k
      & New1202\newline(1,202/60)
      & S/R\newline90/10 & 20,000 \\
    Handle basket & PI05 & SLA 40k
      & Clear200\newline(1,898/60)
      & O/N/R\newline30/50/20 & 20,000 \\
    Manipulate pipette & PI05 & Official PI05 base
      & Full task\newline(2,539/60)
      & OS/CS/R\newline25/62.5/12.5 & 8,534 \\
    \bottomrule
  \end{tabularx}
  \par\smallskip
  {\footnotesize\raggedright
  O/N/R: existing simulation/new simulation/official real;
  S/R: simulation/official real;
  OS/CS/R: official simulation/collected simulation/official real.\par}
\end{table}

\paragraph{Staged pipette training.}
The 2,599 source trajectories comprise 1,000 official simulation, 1,539 collected
simulation, and 60 official real trajectories. We split trajectories
into RIGHT (grasping and positioning), LEFT (alignment), and
LEFT\_PRESS (fine-tuning and pressing). Simulation boundaries follow
the onset of left-arm motion and its downward segment. Real-data
boundaries follow stable right-arm handover and entry into the
pre-press pose region.

The 2,079/520 training/validation split is assigned by source trajectory
and shared across stages. RIGHT uses right-arm segments; LEFT samples
alignment and pressing segments at a ratio of $2:1$. Source sampling
follows Table~\ref{tab:pretraining}.

LEFT\_PRESS uses 506 segments: 306 successful recoveries and 200
first-pass successes, comprising 198 development rollouts and two
earlier demonstrations. The split contains 432 training and 74
validation segments; the two source groups are sampled at 306:200.
Initialization and update counts are listed in Table~\ref{tab:staged-training}.

\begin{table}[htbp]
  \centering
  \caption{Training configurations for the staged pipette policies.}
  \label{tab:staged-training}
  \tableformat
  \begin{tabularx}{\linewidth}{@{}
    >{\raggedright\arraybackslash}p{0.34\linewidth}
    l>{\raggedright\arraybackslash}Xr@{}}
    \toprule
    \textbf{Branch} & \textbf{Method} & \textbf{Initialization} & \textbf{Updates} \\
    \midrule
    RIGHT: grasping and positioning & PI05
      & SLA 30k $\to$ Real600 +6,729 & 10,000 \\
    LEFT: alignment & SLA & SLA 40k & 10,000 \\
    LEFT\_PRESS: fine-tuning and pressing & SLA & LEFT 10k & 2,000 \\
    \bottomrule
  \end{tabularx}
\end{table}

\FloatBarrier
\subsection{Policy and Training}
We use PI05~\citep{pi05} as the standard policy and SLA~\citep{sla}
as the teacher-alignment variant. Both use a PaliGemma
vision--language backbone~\citep{paligemma}, a SigLIP visual
encoder~\citep{siglip}, and a continuous action expert. SLA adds
feature supervision from an OmniVGGT teacher~\citep{omnivggt}
during training. In the staged pipette policy, RIGHT uses PI05, while
LEFT and LEFT\_PRESS use SLA. Initialization checkpoints are listed
in Tables~\ref{tab:pretraining}--\ref{tab:staged-training}.

Both policies receive three RGB views, measured joint state, and a task
instruction. The 14 effective state and action channels comprise 12 arm
joints and two grippers. Predictions contain 16 targets at 10\,Hz,
using joint offsets from the current observation and absolute gripper
targets. Section~\ref{sec:deployment} describes preprocessing and decoding.

Training uses a flow-matching objective, with an additional feature
alignment term for SLA:
\[
  \mathcal{L} = \mathcal{L}_{\mathrm{flow}}
    + \lambda_{\mathrm{align}}\mathcal{L}_{\mathrm{align}},
\]
where $\lambda_{\mathrm{align}}=0$ for PI05 and
$\lambda_{\mathrm{align}}=0.5$ for SLA.

We optimize all policy parameters with AdamW in JAX. Multi-task pretraining
uses four H800 GPUs, with 48 samples per GPU and a global batch size of
192. Sample-loading post-training and pipette whole-task and staged
training use two H800 GPUs, with a global batch size of 96.
The exponential moving average decay is 0.99. Regular task-specific runs
use a peak learning rate of $5\times10^{-6}$;
LEFT\_PRESS fine-tuning uses $1\times10^{-6}$.
Training lengths are given in the configuration tables. We save checkpoints
periodically and select each task's final checkpoint by its simulation
evaluation performance.

\subsection{Deployment}
\label{sec:deployment}
The three RGB views are resized with aspect-ratio-preserving padding to
$224\times224$ and scaled to $[-1,1]$. Measured state is ordered as
left arm (six joints), left gripper, right arm (six joints), and right
gripper. Joint angles use radians; gripper openings use millimeters
divided by 100. State and action normalization uses the checkpoint's
$q_{01}$ and $q_{99}$ statistics. The instruction and normalized state
are tokenized with a maximum length of 200, and the numerical state is
padded from 14 to 32 dimensions. Deployment uses the full measured state.

The prediction horizon is 16 targets at 10\,Hz, spanning 1.6\,s.
After denormalization, every arm-joint offset is added to the same
measured state at prediction time. Gripper targets remain absolute,
are clipped to $[0,1]$, and are converted back to millimeters.
The baseline executes the first eight targets (0.8\,s) before
replanning and holds the last target during inference. In 25\,Hz
simulation, these eight targets span 20 control steps, with
interpolation between targets.

We use the PI05/SLA JAX inference code matching each checkpoint, with
FP32-stored parameters, BF16 computation, and 10 denoising steps.
Checkpoint versions are listed in Table~\ref{tab:results}; each is
loaded with its accompanying normalization file. A launch template
is provided in Appendix~\ref{app:deployment-command}.

\FloatBarrier
\section{Evaluation and Results}
\subsection{Simulation Protocol}
We evaluate our policies using the publicly released RoboSynChallenge
simulation code under the \texttt{random} configuration. For
self-evaluation, we restore a fixed set of 100 previously recorded
physics initializations. The control frequency is 25\,Hz, and each
rollout is limited to 50 seconds of simulated time, corresponding to
1,250 control steps. Success is determined by the environment's
task-specific success criterion. Failed scenes are retained without
filtering or replacement. These experiments use the public simulation
environment; the official preliminary evaluation uses separate private
held-out test settings, as described in the
\href{https://robosyn-bench.net/faq/}{official FAQ}.

We use the organizer-provided PI05 baseline as the reference policy.
Our public-environment evaluations use NVIDIA H800 GPUs. Following the
\href{https://github.com/EDEM-AI/RoboSynChallenge/blob/main/scripts/eval_policy.py}{official evaluation implementation},
Steps and Time follow the official metric computation, with Time
reported in milliseconds. Timing covers observation preprocessing and transfer
through executable action generation, excluding environment stepping.

\subsection{Results}
Table~\ref{tab:results} lists the selected policy, training update count,
and evaluation metrics for each task.
\begin{table}[htbp]
  \centering
  \caption{Per-task simulation evaluation results.}
  \label{tab:results}
  \tableformat
  \begin{tabular*}{\linewidth}{@{\extracolsep{\fill}}llrrrr@{}}
    \toprule
    \textbf{Task} & \textbf{\shortstack[l]{Model /\\training updates}} & \textbf{\shortstack{Successes/\\trials}} & \textbf{\shortstack{Success\\(\%)}} & \textbf{Steps} & \textbf{Time (ms)} \\
    \midrule
    Click bell & PI05 / 50k & 91/100 & 91.00 & 73.87 & 596.07 \\
    Drawer open place & PI05 / 80k & 87/100 & 87.00 & 401.81 & 193.29 \\
    Handle basket & SLA / 70k & 69/100 & 69.00 & 369.20 & 198.76 \\
    Item assembly & PI05 / 50k & 18/100 & 18.00 & 454.34 & 178.34 \\
    Items handover & SLA / 26k & 68/100 & 68.00 & 327.79 & 161.91 \\
    Manipulate pipette & Mixed & 75/100 & 75.00 & 550.41 & 48.93 \\
    Mixer operating & SLA / 76k & 87/100 & 87.00 & 428.10 & 110.48 \\
    Sample loading & SLA / 80k & 3/100 & 3.00 & 496.06 & 145.95 \\
    Table rearrangement & PI05 / 70k & 40/100 & 40.00 & 270.79 & 240.99 \\
    Water pouring & SLA / 60k & 74/100 & 74.00 & 249.98 & 259.41 \\
    \bottomrule
  \end{tabular*}
\end{table}

Table~\ref{tab:pi05-baseline} reproduces the official PI05 (sim)
baseline~\citep{robosynchallenge}, evaluated over 20 trials per task
with a 1,000-step limit.
\begin{table}[htbp]
  \centering
  \caption{Official PI05 (sim) baseline results.}
  \label{tab:pi05-baseline}
  \tableformat
  \begin{tabular*}{\linewidth}{@{\extracolsep{\fill}}lrrrr@{}}
    \toprule
    \textbf{Task} & \textbf{\shortstack{Successes/\\trials}} & \textbf{\shortstack{Success\\(\%)}} & \textbf{Steps} & \textbf{Time (s)} \\
    \midrule
    Click bell & 10/20 & 50.00 & 647.55 & 65.53 \\
    Drawer open place & 11/20 & 55.00 & 664.40 & 67.08 \\
    Handle basket & 10/20 & 50.00 & 663.25 & 66.42 \\
    Item assembly & 0/20 & 0.00 & 1000.00 & 104.29 \\
    Items handover & 7/20 & 35.00 & 791.25 & 80.00 \\
    Manipulate pipette & 2/20 & 10.00 & 953.15 & 95.82 \\
    Mixer operating & 4/20 & 20.00 & 864.50 & 87.11 \\
    Sample loading & 4/20 & 20.00 & 900.05 & 89.97 \\
    Table rearrangement & 12/20 & 60.00 & 612.90 & 61.31 \\
    Water pouring & 7/20 & 35.00 & 877.45 & 87.90 \\
    \bottomrule
  \end{tabular*}
\end{table}

Team Hajimi's official preliminary score was 45.87.
The score weights success rate, action efficiency, and inference
efficiency by 75\%, 20\%, and 5\%, respectively.
Appendix~\ref{app:preliminary-results} gives the per-task results
and their averages.

\section{Ablations and Failure Analysis}
\label{sec:ablations}
We evaluated \texttt{manipulate\_pipette} using a fixed SLA 50k checkpoint,
a 16-action prediction horizon with 10\,Hz action targets, and single-candidate
inference. We tested 24 combinations of approach windows
$A\in\{2,4,8\}$ and press windows $P\in\{2,4,8,12,13,14,15,16\}$,
plus a matched fixed-eight-step control (H8). Windows denote actions
executed before replanning. All 25 configurations shared the same 100
scenes, checkpoint, normalization, right-arm commands, and 1,000-step
episode limit, yielding 2,500 rollouts.

\begin{figure}[htbp]
  \centering
  \includegraphics[width=0.88\linewidth]{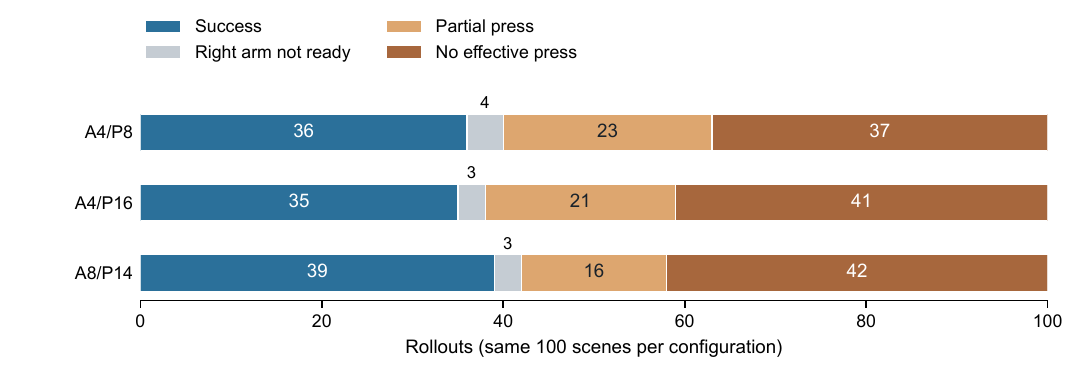}
  \caption{Success and failure outcomes for three configurations on the
  same 100 scenes. Partial pressing means button retraction above 1\,mm
  without official success; ineffective pressing means retraction of at
  most 1\,mm.}
  \label{fig:press-failure-categories}
\end{figure}

Across all 24 window combinations, partial or ineffective pressing
accounts for 92.4--97.2\% of failures. In these episodes, the right arm
is ready and the left arm has reached the approach position
(Figure~\ref{fig:press-failure-categories}).

Changing the window altered which scenes succeeded
(Table~\ref{tab:window-success-turnover}). A8/P14 completed 39/100 scenes,
compared with 36/100 for H8. It recovered 18 H8 failures but failed on
15 H8 successes. The net difference was $+3$ percentage points (pp),
with a paired 95\% interval of $[-8,+14]$\,pp. For A4/P16 versus A4/P8,
12 scenes changed from failure to success and 13 changed in the opposite
direction, leaving one fewer success overall.

\begin{table}[htbp]
  \centering
  \caption{Matched outcomes on 100 shared scenes. Gained: reference
  failure becomes candidate success; lost: reference success becomes
  candidate failure. Net differences are in percentage points.}
  \label{tab:window-success-turnover}
  \tableformat
  \begin{tabular*}{\linewidth}{@{\extracolsep{\fill}}lrrrr@{}}
    \toprule
    \textbf{Candidate vs. reference} & \textbf{\shortstack{Successes\\reference $\to$ candidate}} & \textbf{Gained} & \textbf{Lost} & \textbf{Net (pp)} \\
    \midrule
    A8/P14 vs. H8    & $36\to39$ & 18 & 15 & $+3$ \\
    A4/P16 vs. A4/P8 & $36\to35$ & 12 & 13 & $-1$ \\
    \bottomrule
  \end{tabular*}
\end{table}

When $P$ increased from 8 to 16, scenes with partial-press failures under
P8 succeeded under P16 in 34.8--42.1\% of cases across the three $A$
values, compared with 8.1--18.6\% of scenes without an effective press
under P8 (Table~\ref{tab:window-failure-transitions}). Longer windows
were more likely to complete an already partial press than to recover
a rollout with no effective press. In Episode 007, P16 continued pressing
past the P8 replanning time, while the P8 rollout withdrew before success
(Figure~\ref{fig:case-press-continuity}). Appendix~\ref{app:execution-window-results}
contains the full matrix, cohort results, repeated runs, and rollout traces.

\FloatBarrier
\section{Limitations and Conclusion}
PI05 and SLA share the curated training pool and joint-space interface,
with task-specific checkpoints selected by simulation performance.
The selected policies achieved 87/100 successes on
\texttt{mixer\_operating} and 75/100 on \texttt{manipulate\_pipette}
(Table~\ref{tab:results}).

Pipette failures were concentrated after alignment, at the point of
button depression. Longer windows give a partial press more time before
replanning, but also delay the next observation. The matched outcomes
show no consistent gain from increasing this interval for all scenes.
Whether these timing effects persist with other checkpoints or on real
robots remains untested.

\clearpage
\bibliographystyle{unsrtnat}
\bibliography{references}

\clearpage
\appendix
\setcounter{figure}{0}
\setcounter{table}{0}
\renewcommand{\thefigure}{\Alph{section}.\arabic{figure}}
\renewcommand{\thetable}{\Alph{section}.\arabic{table}}
\renewcommand{\theHfigure}{appendix.\Alph{section}.\arabic{figure}}
\renewcommand{\theHtable}{appendix.\Alph{section}.\arabic{table}}
\makeatletter
\@addtoreset{figure}{section}
\@addtoreset{table}{section}
\makeatother

\section{Deployment Launch Template}
\label{app:deployment-command}
The following template specifies the joint14 deployment interface.
The entry point \texttt{deploy\_joint14.py} requires adaptation to the
robot SDK. Replace the paths with the matching inference environment
and a checkpoint from Table~\ref{tab:results}, retaining both its
\texttt{params/} and \texttt{assets/} directories. The normalization
path must point to that checkpoint's task-specific asset directory.

\begingroup
\small
\begin{verbatim}
export PYTHONPATH=/path/to/matching/SLA/src:$PYTHONPATH
export CKPT=/path/to/selected_checkpoint
CUDA_VISIBLE_DEVICES=0 python deploy_joint14.py \
  --checkpoint "$CKPT" \
  --norm "$CKPT/assets/<asset_id>/norm_stats.json" \
  --action-horizon 16 \
  --execute-steps 8 \
  --control-hz 10 \
  --denoise-steps 10
\end{verbatim}
\endgroup

\FloatBarrier
\section{Official Preliminary Results}
\label{app:preliminary-results}
Table~\ref{tab:preliminary-results} lists Team Hajimi's official
preliminary results in the same task order as Table~\ref{tab:results}.
The average is computed over all ten tasks, each evaluated on 100 trials.

\begin{table}[htbp]
  \centering
  \caption{Team Hajimi's official preliminary evaluation results.
  Values are rounded to two decimal places.}
  \label{tab:preliminary-results}
  \tableformat
  \begin{tabular*}{\linewidth}{@{\extracolsep{\fill}}lrrrr@{}}
    \toprule
    \textbf{Task} & \textbf{Score} & \textbf{Success (\%)} & \textbf{Steps} & \textbf{Time (ms)} \\
    \midrule
    \textbf{Average} & \textbf{45.87} & \textbf{53.80}
      & \textbf{396.52} & \textbf{165.65} \\
    \midrule
    Click bell & 67.22 & 73.00 & 135.88 & 242.72 \\
    Drawer open place & 44.31 & 51.00 & 627.50 & 136.86 \\
    Handle basket & 55.15 & 68.00 & 396.26 & 153.89 \\
    Item assembly & 41.37 & 49.00 & 384.46 & 154.09 \\
    Items handover & 52.27 & 68.00 & 327.79 & 161.91 \\
    Manipulate pipette & 34.25 & 38.00 & 712.72 & 138.92 \\
    Mixer operating & 52.36 & 62.00 & 353.45 & 161.65 \\
    Sample loading & 2.41 & 3.00 & 496.06 & 145.95 \\
    Table rearrangement & 46.51 & 54.00 & 252.56 & 181.84 \\
    Water pouring & 62.86 & 72.00 & 278.56 & 178.63 \\
    \bottomrule
  \end{tabular*}
\end{table}

\input{appendix_step_ablation}

\end{document}

%% file: appendix_step_ablation.tex
\clearpage
\section{Additional Execution-Window Results}
\label{app:execution-window-results}
\subsection{Full Matrix and Expanded Evaluation}
All results below use the fixed SLA 50k checkpoint and the 1,000-step
budget described in Section~\ref{sec:ablations}. The 100 scenes comprise 20 initial tuning
scenes, 40 previously inspected scenes, and 40 new scenes locked after
execution-policy selection.

\begin{figure}[htbp]
  \centering
  \includegraphics[width=0.94\linewidth]{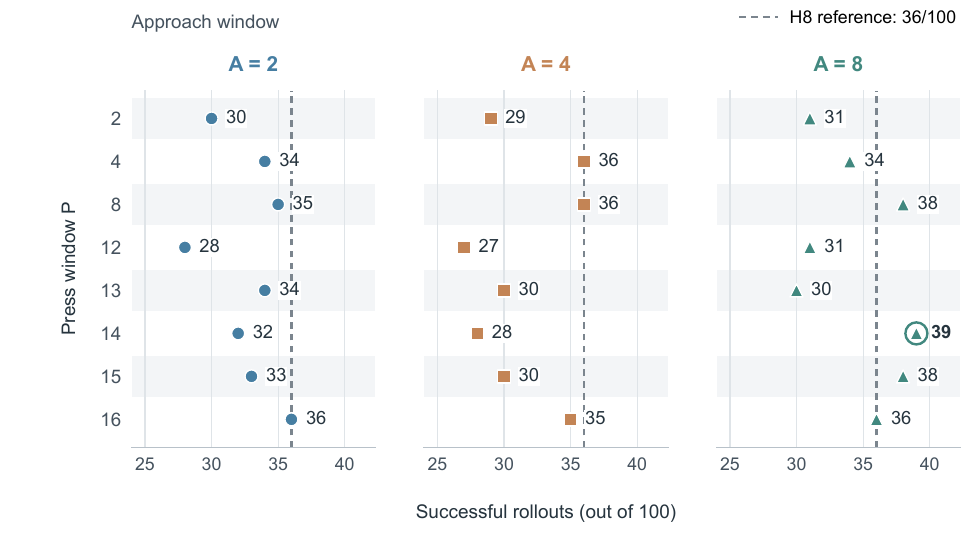}
  \caption{Execution-window comparison across all 24 settings. Points
  report successes on the same 100 scenes; dashed lines mark the H8
  reference (36/100). The ring marks A8/P14, the highest observed count
  (39/100).}
  \label{fig:full-window-matrix}
\end{figure}

\begin{table}[htbp]
  \centering
  \caption{Success counts by evaluation cohort.}
  \label{tab:window-cohorts}
  \tableformat
  \begin{tabular*}{\linewidth}{@{\extracolsep{\fill}}lrrrr@{}}
    \toprule
    \textbf{Configuration} & \textbf{Initial 20} & \textbf{Inspected 40} & \textbf{New locked 40} & \textbf{All 100} \\
    \midrule
    H8     & 8/20  & 14/40 & 14/40 & 36/100 \\
    A4/P8  & 7/20  & 15/40 & 14/40 & 36/100 \\
    A4/P16 & 10/20 & 15/40 & 10/40 & 35/100 \\
    A8/P14 & 9/20  & 16/40 & 14/40 & 39/100 \\
    \bottomrule
  \end{tabular*}
\end{table}

\begin{table}[htbp]
  \centering
  \caption{Repeated evaluation on the same initial 20 scenes.
  Each run contains 20 rollouts. The last column counts scenes whose
  success outcome changes across runs.}
  \label{tab:window-repeats}
  \tableformat
  \begin{tabular*}{\linewidth}{@{\extracolsep{\fill}}lrrrr@{}}
    \toprule
    \textbf{Configuration} & \textbf{Run 1} & \textbf{Run 2} & \textbf{Run 3} & \textbf{Changed outcomes} \\
    \midrule
    H8     & 8/20  & 6/20  & 6/20  & 4/20 \\
    A4/P8  & 7/20  & 6/20  & 9/20  & 7/20 \\
    A4/P16 & 10/20 & 11/20 & 11/20 & 6/20 \\
    \bottomrule
  \end{tabular*}
\end{table}

\clearpage
\subsection{Paired Differences and Response by Failure Type}
\begin{figure}[htbp]
  \centering
  \includegraphics[width=0.97\linewidth]{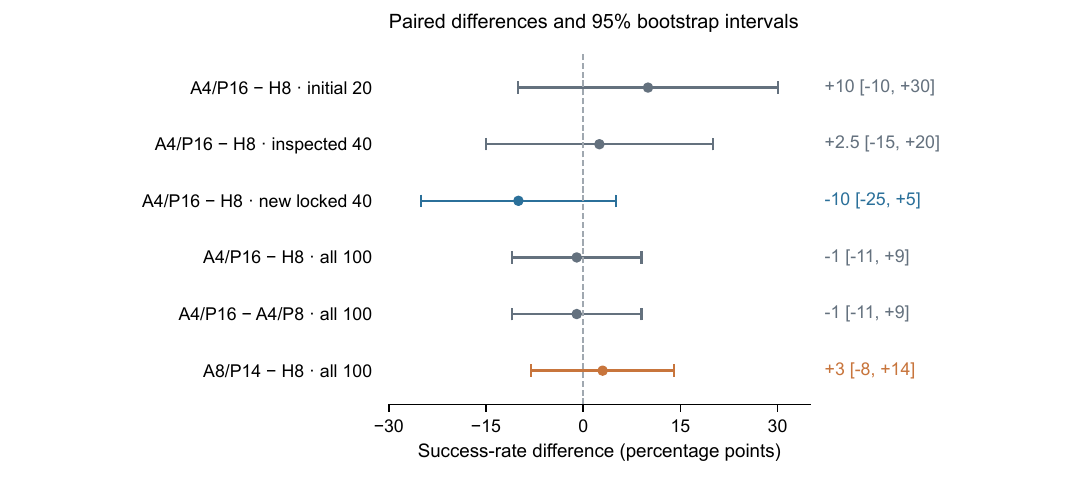}
  \caption{Paired success-rate differences with marginal 95\% bootstrap
  intervals from 5,000 resamples of shared scenes. The new 40-scene cohort
  is the prospective comparison; the combined 100 include the previously
  inspected scenes. The A8/P14 comparison follows the 24-setting exploration.}
  \label{fig:paired-window-differences}
\end{figure}

\begin{table}[htbp]
  \centering
  \caption{P16 success by observed P8 failure type, with the approach
  window held fixed. Each cell reports P16 successes divided by the number
  of scenes in that P8 category, followed by the percentage.}
  \label{tab:window-failure-transitions}
  \tableformat
  \begin{tabular*}{\linewidth}{@{\extracolsep{\fill}}lrr@{}}
    \toprule
    \textbf{Approach window} & \textbf{\shortstack{Partial press under P8\\success under P16}} & \textbf{\shortstack{No effective press under P8\\success under P16}} \\
    \midrule
    A2 & 8/19 (42.1\%) & 8/43 (18.6\%) \\
    A4 & 9/23 (39.1\%) & 3/37 (8.1\%) \\
    A8 & 8/23 (34.8\%) & 5/36 (13.9\%) \\
    \bottomrule
  \end{tabular*}
\end{table}

\clearpage
\subsection{Illustrative Rollouts}
\begin{figure}[htbp]
  \centering
  \includegraphics[width=\linewidth]{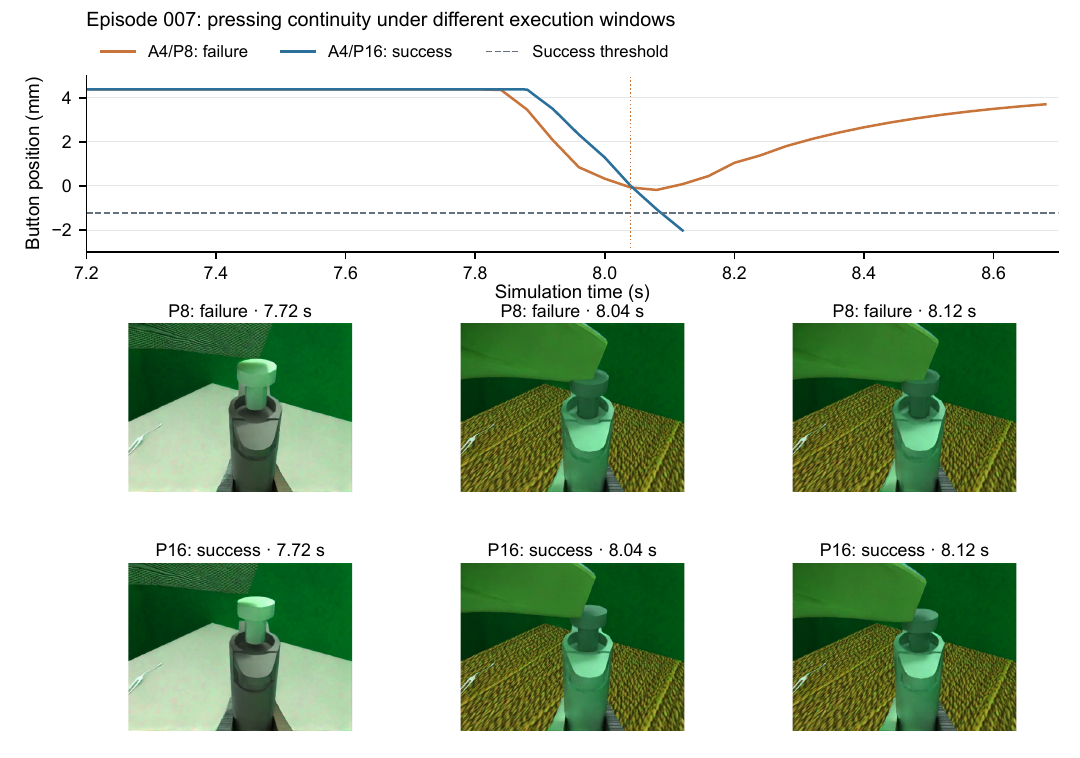}
  \caption{Episode 007: A4/P8 withdraws before success, while A4/P16
  continues pressing and succeeds. The dotted line marks the P8 replanning
  time. Frames are unaltered right-wrist video crops at matched timestamps.
  Contact states differ between rollouts, so this example illustrates
  execution continuity without isolating its causal effect.}
  \label{fig:case-press-continuity}
\end{figure}

\begin{figure}[htbp]
  \centering
  \includegraphics[width=\linewidth]{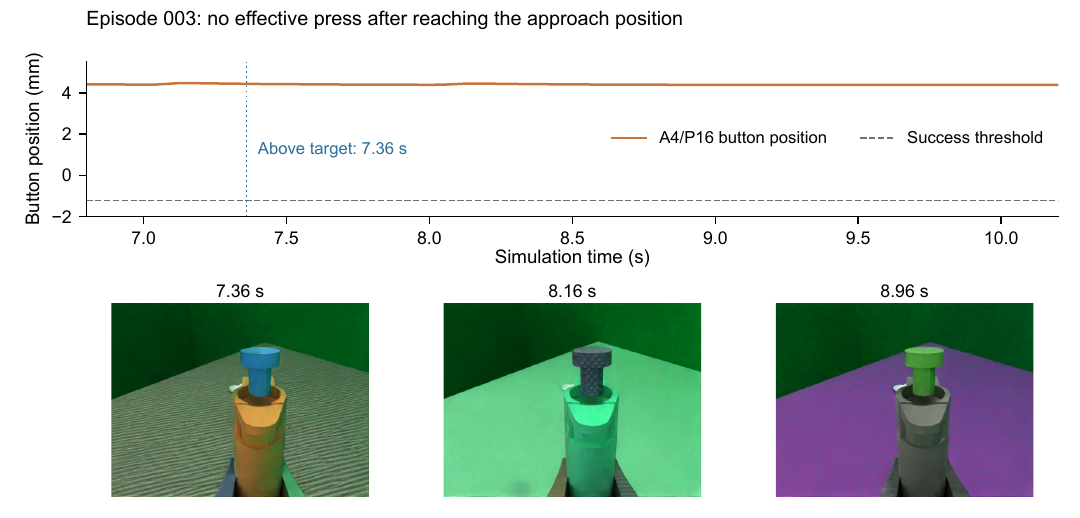}
  \caption{Episode 003: A4/P16 reaches the position above the target at
  7.36\,s but produces no effective press. The minimum recorded button
  coordinate is $+4.393$\,mm. Frames are unaltered right-wrist video crops;
  reaching the approach position alone does not establish successful contact.}
  \label{fig:case-no-effective-press}
\end{figure}